\documentclass[acmtog]{acmart}
\usepackage{amsmath}
\usepackage{graphicx}
\usepackage{booktabs}
\usepackage{enumitem}
\usepackage{array}
\usepackage{xcolor}

\newcommand{\methodname}{\textsc{TwinRecon}}
\AtBeginDocument{%
  }

\copyrightyear{2026}
\acmYear{2026}
\setcopyright{cc}
\setcctype{by}
\acmConference[SA Conference Papers '26]{SIGGRAPH Asia 2026 Conference Papers}{December 01--04, 2026}{Kuala Lumpur, Malaysia}
\acmBooktitle{SIGGRAPH Asia 2026 Conference Papers (SA Conference Papers '26), December 01--04, 2026, Kuala Lumpur, Malaysia}
\acmDOI{10.1145/3829340.3842183}
\acmISBN{979-8-4007-2842-6/2026/12}

\begin{document}

\title{\methodname{}: Unposed Generative Reconstruction via Coupled Shape-Pointmap Diffusion}

\author{Jinjian Zhao}
\affiliation{%
  \institution{SSE, The Chinese University of Hong Kong, Shenzhen}
  \city{Shenzhen}
  \country{China}
}
\affiliation{%
  \institution{VAST}
  \city{Beijing}
  \country{China}
}
\email{zhaojinjian@cuhk.edu.cn}
\authornote{These authors contributed equally to this work.}

\author{Jiahao Chang}
\affiliation{%
  \institution{SSE, The Chinese University of Hong Kong, Shenzhen}
  \city{Shenzhen}
  \country{China}
}
\email{jiahaochang@link.cuhk.edu.cn}
\authornotemark[1]

\author{Yushuang Wu}
\affiliation{%
  \institution{VAST}
  \city{Beijing}
  \country{China}
}
\email{yushuangwu@link.cuhk.edu.cn}
\authornote{Project leader.}

\author{Xianzu Wu}
\affiliation{%
  \institution{SSE, The Chinese University of Hong Kong, Shenzhen}
  \city{Shenzhen}
  \country{China}
}
\affiliation{%
  \institution{Shenzhen Loop Area Institute}
  \city{Shenzhen}
  \country{China}
}
\email{xianzuwu@gmail.com}

\author{Yan-Pei Cao}
\affiliation{%
  \institution{VAST}
  \city{Beijing}
  \country{China}
}
\email{caoyanpei@gmail.com}

\author{Zi-Xin Zou}
\affiliation{%
  \institution{VAST}
  \city{Beijing}  
  \country{China}
}
\email{zouzx1997@gmail.com}
\authornote{Corresponding authors.}

\author{Xiaoguang Han}
\affiliation{%
  \institution{SSE, The Chinese University of Hong Kong, Shenzhen}
  \city{Shenzhen}
  \country{China}
}
\affiliation{%
  \institution{Shenzhen Loop Area Institute}
  \city{Shenzhen}
  \country{China}
}
\email{hanxiaoguang@cuhk.edu.cn}
\authornotemark[3]

\renewcommand{\shortauthors}{Zhao et al.}

\begin{abstract}
Reconstructing 3D objects from sparse, unposed multi-view images presents a tightly coupled challenge: accurately recovering camera poses requires strict grounding to visible pixels, while completing unobserved regions relies on global generative priors.
Recent hybrid pipelines attempt to bridge this gap by conditioning 3D diffusion models on features extracted from unposed, feed-forward reconstructors.
However, treating dense 2D–3D correspondences as decoupled, static conditions leads to inherent coordinate inconsistencies. This separation necessitates brittle, multi-stage alignment processes and precludes deep spatial synchronization between the estimated poses and the generated geometry.
To address this fundamental tension, we introduce~\textbf{\methodname{}}, a novel generative framework that reformulates sparse, unposed 3D reconstruction as the joint diffusion of 3D canonical geometry and dense pixel-aligned pointmaps. By explicitly modeling view-dependent observations and 3D generation within a shared canonical space, \methodname{} enables a mutually reinforcing generation process. We achieve this via a dual-branch Diffusion Transformer (DiT) equipped with shared self-attention and modality-specific conditioning. Throughout the denoising trajectory, the two branches mutually refine each other: pointmaps strictly anchor the geometry to localized pixel-level evidence, while the global 3D geometry prior provides structural coherence and enforces cross-view consistency. This coupled evolution ensures the recovered geometry is precisely synchronized with the input pixels, naturally yielding robust camera pose recovery via standard PnP optimization. Extensive experiments on OmniObject3D and Dora-bench demonstrate that \methodname{} establishes a new state-of-the-art in both geometric fidelity and pose accuracy. Furthermore, our generated pointmaps serve as a robust primitive for downstream graphics tasks, 
enabling seamless texture baking and instance-level scene composition from in-the-wild {{inputs}}.

\end{abstract}

\ccsdesc[500]{Computing methodologies~Computer graphics}
\keywords{Multi-View 3D Reconstruction, 3D Generation, Cross-Modal Learning}

\begin{teaserfigure}
  \centering
  \includegraphics[width=0.85\textwidth]{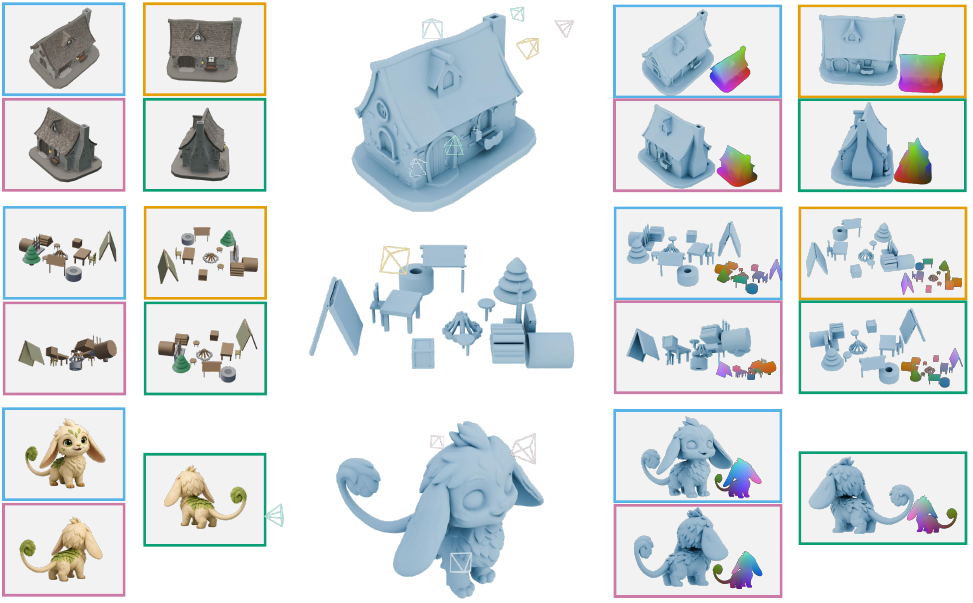}
  \caption{{{We propose TwinRecon for sparse, unposed multi-view 3D object reconstruction and camera pose recovery. Our method jointly generates canonical 3D geometry and per-view canonical pointmaps, coupling global shape completion with dense pixel-to-geometry correspondences to produce complete, view-grounded shapes and recover camera poses.}}}
  \Description{We propose TwinRecon for sparse, unposed multi-view 3D object reconstruction and camera pose recovery. Our method jointly generates canonical 3D geometry and per-view canonical pointmaps, coupling global shape completion with dense pixel-to-geometry correspondences to produce complete, view-grounded shapes and recover camera poses.}
  \label{fig:teaser}
\end{teaserfigure}

\maketitle

\section{Introduction}
\label{sec:intro}
Reconstructing high-fidelity 3D assets from sparse, unposed multi-view images is a fundamental challenge in computer graphics and vision. The problem requires satisfying two intrinsically conflicting objectives: enforcing precise geometric alignment to visible pixel evidence, and plausibly completing unobserved regions. Multi-view reconstruction methods~\cite{wang2025vggt,wang2024dust3r,lin2025depth} excel at the former, leveraging robust image-grounded cues to recover visible surfaces, but they fundamentally fail to hallucinate complete, watertight geometry under sparse or self-occluded observations. Conversely, the recent explosion of 3D generative models~\cite{li2025triposg,zhao2025hunyuan3d20,zhang20233dshape2vecset,xiang2025trellis2} has demonstrated remarkable shape completion capabilities through learned priors. However, these models typically operate in a purely object-centric manner, lacking the explicit 2D–3D correspondence mechanisms necessary for accurate multi-view image grounding. Consequently, effectively marrying the local precision of reconstruction with the global hallucination power of generation remains a non-trivial open problem.

Recent efforts to bridge this gap typically adopt a decoupled pipeline, injecting features from unposed, feed-forward reconstructors (e.g., VGGT~\cite{wang2025vggt}) into 3D diffusion models as external conditioning signals (e.g., ReconViaGen~\cite{chang2025reconviagen}). While this improves view grounding compared to models restricted to fixed view configurations, these external conditions are fundamentally static and often reside in view-dependent coordinate systems, such as one anchored to the first frame. This creates an inherent spatial discrepancy with the generation target's \textit{canonical} space. Resolving this discrepancy requires an additional, brittle post-hoc alignment stage. This separation not only introduces cumulative errors but, crucially, precludes any deep spatial synchronization between the estimated camera poses and the generated geometry during the denoising process.

To overcome these fundamental limitations, we argue that multi-view reconstruction and camera pose alignment should not be treated as sequential, decoupled stages. Instead, they are tightly coupled problems that are best resolved within a \textit{unified} generative process. In our perspective, visible pixels provide crucial ``view-aware'' spatial constraints, while global 3D generative priors serve to regularize cross-view alignment and structure. This bidirectional dependency dictates that 2D–3D correspondences and 3D geometry must evolve simultaneously, mutually reinforcing each other within a shared coordinate system to promote both global coherence and local accuracy.

To this end, we introduce \textbf{\methodname{}}, a unified generative framework that achieves seamless integration of 3D generative reconstruction and camera pose alignment. We reformulate these traditionally separate tasks into a joint denoising process. To bridge the gap between view-dependent 2D observations and object-centric 3D geometry, we represent dense pixel-to-geometry (2D–3D) correspondences through explicitly generated canonical pointmaps. By bringing both modalities into a shared canonical space, \methodname{} allows both the 3D geometry and the multi-view correspondences to emerge through a single, coupled diffusion pipeline.

At the heart of \methodname{} is a dual-branch Diffusion Transformer (DiT) designed to manage the heterogeneous nature of these two modalities. The architecture facilitates bidirectional communication between global 3D geometry tokens and pixel-aligned pointmap tokens via shared self-attention layers. This core mechanism ensures that global shape hypotheses and localized correspondence cues continually interact and reconcile throughout the denoising trajectory. Furthermore, to effectively ingest multi-view evidence, we employ modality-specific conditioning: the geometry branch utilizes cross-attention to aggregate a global, view-agnostic context, while the pointmap branch relies on pixel-aligned feature fusion to strictly enforce localized correspondence fidelity. During inference, the generated canonical pointmaps provide dense, coordinate-consistent pixel-to-geometry matches, enabling highly robust camera pose recovery through a standard Perspective-n-Point (PnP) solver with outlier rejection.

{{
Experiments show that integrating explicit pixel-to-geometry correspondence modeling into the generative process yields a synergistic improvement in both geometric fidelity and pose recovery accuracy. On OmniObject3D and Dora-bench, \methodname{} outperforms recent generative reconstruction baselines in geometry fidelity and achieves a substantial margin of improvement in both relative and absolute pose accuracy. 
Beyond standard benchmarks, we demonstrate in-the-wild reconstruction and downstream applications leveraging generated pointmaps, including texture generation and instance-level scene reconstruction.
}}

In summary, our contributions are as follows:
{{
\begin{itemize}[leftmargin=8pt]
    \item We reformulate sparse, unposed multi-view 3D reconstruction as a joint generative task. By coupling 3D shape generation and dense pixel-to-geometry correspondences within a shared canonical latent domain, we ensure intrinsic spatial synchronization between pixel-aligned pointmaps and 3D geometry.

    \item We introduce a dual-branch DiT denoiser that tightly couples geometry and pointmap tokens through shared self-attention and modality-tailored conditioning. This architecture enables shape generation and correspondence prediction to mutually reinforce each other during the denoising trajectory.

    \item We demonstrate state-of-the-art multi-view object reconstruction and pose recovery performance on OmniObject3D and Dora-bench, alongside robust generalization to in-the-wild inputs and downstream applications like texture baking and scene composition.
\end{itemize}
}}

\begin{figure*}[!t]
  \centering
  \includegraphics[width=\textwidth]{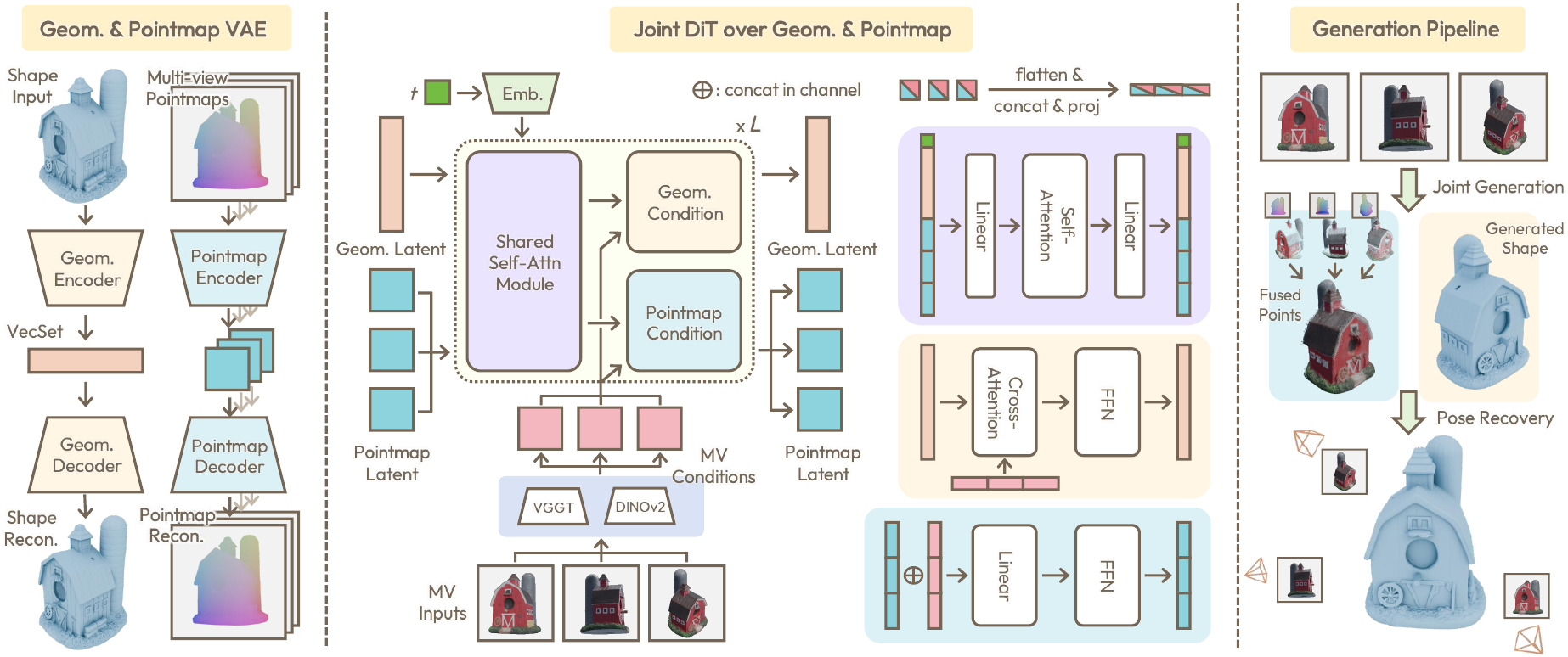}
  \caption{Overview of \methodname{}. Left: geometry and pointmap VAEs encode dense point clouds and multi-view pointmaps into VecSet and per-view pointmap latents. Middle: a joint DiT denoiser couples geometry and pointmap latents through shared self-attention, while injecting multi-view conditions in modality-specific forms: view-aggregated conditioning for geometry and pixel-aligned conditioning for pointmaps. Right: the denoised latents are decoded into a 3D shape and per-view pointmaps; the generated pointmaps further provide dense 2D--3D correspondences for pose recovery.}
  \Description{Method pipeline showing VAE latent construction, joint geometry-pointmap DiT denoising with shared attention and modality-specific conditioning, and generation outputs including shape reconstruction, pointmap reconstruction, and pose recovery.}
  \label{fig:method_pipeline}
\end{figure*}

\section{Related Work}
\label{sec:related}

\paragraph{3D Generation} 
Early learning-based 3D generation spanned various representations, including voxels, point clouds, and implicit fields~\cite{wu2016learning,luo2021diffusion,zheng2022sdf}. Recent breakthroughs are largely driven by 3D latent diffusion, which learns generative priors in a compressed latent space. Existing methods generally follow two architectural lines: (1) The \textit{VecSet} line~\cite{zhang20233dshape2vecset}, which represents geometry as an unordered set of tokens, popularized by systems like 
{{Clay~\cite{zhang2024clay}, Direct3D~\cite{cao2024direct3d}}}, 
TripoSG~\cite{li2025triposg} and Hunyuan3D~\cite{zhao2025hunyuan3d20}. (2) The \textit{SLAT} line~\cite{xiang2025structured}, which utilizes structured sparse latents to achieve high-resolution {{outputs~\cite{xiang2025trellis2,wu2025direct3ds2,he2026hitem3d, ye2025hi3dgen}}}. 
While these models excel at hallucinating plausible geometry for unobserved regions, they are typically designed for unconditional or single-view generation. Their lack of explicit image grounding and pose-awareness makes them insufficient for multi-view reconstruction where cross-view consistency is paramount.

\paragraph{Multi-View 3D Reconstruction}
Classical reconstruction relies on feature matching and surface fusion (e.g., COLMAP~\cite{schonberger2016structure}). Modern Large Reconstruction Models (LRMs) have transitioned to feed-forward prediction using triplanes or 3D Gaussians~\cite{hong2023lrm,tang2024lgm,xu2024grm}, offering rapid inference but often struggling with occluded surfaces. For unposed or weakly calibrated scenarios, pointmap foundation models such as DUSt3R~\cite{wang2024dust3r} and VGGT~\cite{wang2025vggt} bypass traditional SfM by directly predicting dense 3D points and camera parameters. While these reconstruction-centric models provide strong view-grounding and robust 2D--3D correspondences, they are fundamentally constrained by visible evidence. Consequently, they often fail to produce complete, watertight geometry when observations are sparse or self-occluded.

\paragraph{Generative Reconstruction}
To harness both the fidelity of reconstruction and the completeness of generation, recent hybrid pipelines have emerged. One category lifts 2D diffusion priors into 3D via optimization or multi-view synthesis~\cite{liu2023zero,voleti2024sv3d,xu2024instantmesh}, yet often struggles with inter-view inconsistency. 
{{
Joint pose and 3D structure estimation has also been explored in non-feed-forward, analysis-by-synthesis formulations. SparseAGS, for example, jointly addresses sparse-view camera pose estimation and 3D reconstruction through generative synthesis \cite{zhao2024sparseags}.
}} 
More recent approaches, such as ReconViaGen~\cite{chang2025reconviagen} and UniRecGen~\cite{huang2026unirecgen}, incorporate reconstruction-guided features as conditioning signals to anchor 3D diffusion. While these methods improve grounding, they typically treat dense 2D--3D correspondences as static external conditions or post-hoc outputs, failing to achieve deep synchronization between pixels and geometry. Other works like CUPID~\cite{huang2025cupid}, Mix3R~\cite{lin2026mix3r}, and SAM3D~\cite{sam3d} attempt to jointly model shape and pose. However, they still lack a mechanism to explicitly and consistently unify dense multi-view correspondences with the 3D object within a shared canonical space.

Our work, \methodname{}, introduces a shift in this paradigm by formulating per-view canonical pointmaps as joint generative variables alongside 3D geometry. Unlike previous decoupled frameworks, \methodname{} learns the joint distribution of pixel-level correspondences and object-level geometry within a unified diffusion process. By establishing this explicit bidirectional link in a shared canonical coordinate system, correspondence prediction and shape completion mutually reinforce each other. This integration ensures that the generated geometry is not only globally plausible but also maintains strict local consistency with multi-view observations through synchronized spatial grounding.

{{
\section{Method}
\label{sec:method}
Given a sparse set of $N$ images $\{\mathbf{I}_v\}_{v=1}^N$ of an object, our goal is to reconstruct its high-fidelity 3D geometry while simultaneously recovering the camera poses aligned to a unified canonical space. To achieve this, we propose a joint generative framework that bypasses the limitations of decoupled reconstruction pipelines. The core of our method lies in the simultaneous denoising of two synergistic modalities: a 3D geometry latent $\mathbf{z}^{\mathrm{geo}}$ and a set of per-view canonical pointmaps $\{\mathbf{M}_v\}_{v=1}^N$. 
{{
Throughout this paper, we use \emph{geometry} to refer specifically to the canonical 3D mesh/shape output, whereas pointmaps denote per-view dense pixel-to-canonical-3D correspondences.
}}
This joint formulation allows global geometric priors and local pixel-level correspondences to mutually refine each other, ensuring that the synthesized geometry is both globally coherent and precisely synchronized with the input observations. 

In the following sections, we first introduce the preliminary generative foundations (Sec.~\ref{sec:preliminary}). We then describe the dense pixel-to-geometry correspondence representation (Sec.~\ref{sec:pointmap}) and the architecture of our Dual-Branch Diffusion Transformer (Sec.~\ref{sec:diffusion}). Finally, we detail the robust camera pose recovery process derived from our generated pointmaps (Sec.~\ref{sec:pose-recovery}).
}}

\subsection{Preliminary}
\label{sec:preliminary}
\subsubsection{VecSet Representation.}
We represent the object geometry in a canonical coordinate system (normalized in $[-1, 1]$ space) using the 3DShape2VecSet framework~\cite{zhang20233dshape2vecset}. Given a target 3D shape $S$, a pretrained 3D autoencoder maps it into a compact latent VecSet:
\begin{equation}
  z^{\mathrm{geo}}
  =
  E_{\mathrm{geo}}(S)
  \quad
  z^{\mathrm{geo}} \in \mathbb{R}^{M \times d_{\mathrm{geo}}},
\end{equation}
where $M$ is the number of geometry tokens. To recover the explicit 3D shape from a generated latent $z^{\mathrm{geo}}$, a geometry decoder is utilized:
\begin{equation}
  \hat{S}
  =
  D_{\mathrm{geo}}(\hat{z}^{\mathrm{geo}}).
\end{equation}
This token-based representation is well-suited for Transformer-based diffusion models and serves as the geometric modality in our joint generative process.

\subsubsection{Flow Matching.}
We adopt rectified flow formulation~\cite{rectifiedflow} to model the denoising process. For a clean latent $z_0$ and Gaussian noise $\epsilon \sim \mathcal{N}(0,I)$, the linear probability path is defined as:
\begin{equation}
  z_t
  =
  (1-t)z_0 + t\epsilon,
  \quad t \in [0,1].
\end{equation}
The denoiser $v_{\theta}$ is trained to predict the velocity field that maps noisy latents toward the data distribution by minimizing the following objective:
\begin{equation}
  \label{eq:flow-loss}
  \mathcal{L}_{\mathrm{FM}}
  =
  \mathbb{E}_{t,z_0,\epsilon}
  \left\|
  v_{\theta}(z_t,t,c)
  -
  (\epsilon-z_0)
  \right\|_2^2,
\end{equation}
where $c$ represents the conditioning signals extracted from the multi-view observations.
In Section~\ref{sec:diffusion}, we instantiate this objective for the joint generation of geometry and pointmap latents.

{{
\subsection{Dense Pixel-to-Geometry Correspondence Representation}\label{sec:pointmap}

To achieve a seamless integration of geometry synthesis and camera alignment, we must establish a representation that bridges the gap between the view-dependent image domain and the object’s canonical 3D space. 
Instead of modeling rotation and translation~\cite{sam3d}, we propose to model pixel-to-geometry correspondences explicitly through \textbf{canonical pointmaps}. Formally, given an input image $\mathbf{I}_v$ captured from an arbitrary perspective $v$, we define its corresponding pointmap $\mathbf{M}_v \in \mathbb{R}^{H \times W \times 3}$ as a dense coordinate map. 
For each pixel ${{\mathbf{p}}}$ in the image, the pointmap directly stores the corresponding 3D coordinates $\mathbf{x} \in \mathbb{R}^3$ of the visible surface point projected at that pixel, defined in the object’s canonical space:
\begin{equation}
\mathbf{M}_v({{\mathbf{p}}}) = \mathbf{x}_{can}, \quad \mathbf{x}_{can} \in \mathcal{S}_{can}
\end{equation}
where $\mathcal{S}_{can}$ denotes the shared canonical geometric space. This representation effectively "unrolls" the 3D surface into the 2D image plane, establishing a direct, pixel-wise lookup between observation and canonical geometry.

The canonical pointmap possesses several unique properties that are critical for our joint denoising framework: (1) \textbf{Coordinate Consistency:} Defined in the same canonical space as the 3D geometry $\mathcal{G}$, pointmaps provide a unified reference frame that eliminates the need for brittle post-hoc alignment. (2) \textbf{Pixel-Geometry Coupling:} $\mathbf{M}_v$ bridges pixel and geometry modalities, enabling the model to enforce localized image-grounded constraints via pixel-aligned features while maintaining global structural integrity through shared priors. (3) \textbf{Robust Pose Recovery:} By establishing dense 2D--3D matches, pointmaps transform pose estimation from a prone-to-error regression task into a robust geometric optimization problem (e.g., via PnP), enhancing resilience to outliers.

\paragraph{Pointmap Encoding and Decoding}
To bridge the canonical pointmaps with our latent diffusion framework, we compress each view-dependent pointmap into a compact latent space. Each pointmap $\mathbf{M}_v$ for view $v \in \{1, \dots, N\}$ is encoded independently to obtain its latent representation:
\begin{equation}
    \mathbf{z}_{0,v}^{\mathrm{pm}} = E_{\mathrm{pm}}(\mathbf{M}_v), \quad \mathbf{z}_{0,v}^{\mathrm{pm}} \in \mathbb{R}^{h \times w \times d_{\mathrm{pm}}},
\end{equation}
where $h \times w$ denotes the spatial resolution of the 2D latent tokens. These per-view latents are then organized as an ordered sequence $\mathbf{z}_0^{\mathrm{pm}} = (\mathbf{z}_{0,1}^{\mathrm{pm}}, \dots, \mathbf{z}_{0,N}^{\mathrm{pm}})$ for the subsequent joint denoising process. The corresponding decoder $D_{\mathrm{pm}}$ recovers the coordinate maps from the latents:
\begin{equation}
    \hat{\mathbf{M}}_v = D_{\mathrm{pm}}(\mathbf{z}_{v}^{\mathrm{pm}}).
\end{equation}

In practice, we adapt $E_{\mathrm{pm}}$ and $D_{\mathrm{pm}}$ from a pre-trained Flux VAE~\cite{flux} by repurposing its RGB input and output channels to represent the XYZ canonical coordinates $\mathbf{x}_{can}$. To ensure that the latent space preserves high-frequency geometric details, we fine-tune the VAE with an $L_1$ coordinate reconstruction loss and Kullback-Leibler (KL) regularization on our curated, object-centric dataset consisting of rendered canonical pointmaps:
\begin{equation}
    \mathcal{L}_{\mathrm{vae}}^{\mathrm{pm}} = \sum_{v=1}^{N} \|\hat{\mathbf{M}}_v - \mathbf{M}_v\|_1 + \lambda_{\mathrm{kl}} \mathcal{L}_{\mathrm{kl}}^{\mathrm{pm}}.
\end{equation}
This encoding-decoding scheme provides a continuous and robust latent domain, enabling the diffusion model to focus on learning the complex cross-modal distribution between 3D geometry and dense pixel--geometry correspondences.
}}

{{
\subsection{Joint Generation via Dual-Branch Diffusion Transformer}\label{sec:diffusion}
To resolve the tension between global completion and local fidelity, we move beyond decoupled pipelines and propose a joint generative framework. This approach models the evolution of 3D geometry and 2D correspondences as a coupled denoising process within a unified latent space (Figure~\ref{fig:method_pipeline}).
Specifically, we implement the denoiser $v_{\theta}$ using a Dual-Branch Diffusion Transformer (DiT) architecture. The core innovation lies in its ability to facilitate cross-modal communication while injecting multi-view evidence through mechanisms tailored to each generative modality.

\subsubsection{Multi-view Conditioning}
Following \cite{chang2025reconviagen}, we integrate multi-view priors to guide the generative process. Specifically, we employ VGGT~\cite{wang2025vggt} to extract cross-view fused features encoding spatial consistency and visible geometry, complemented by DINOv2~\cite{oquab2024dinov2} for per-view semantic and categorical cues. These features are integrated via a condition network:
\begin{equation}
  c = (c_1,\ldots,c_N) = \phi_{\mathrm{cond}} \left( \mathcal{F}_{\mathrm{vggt}}(I), \{\mathcal{F}_{\mathrm{dino}}(I_k)\}_{k=1}^{N} \right),
\end{equation}
where $c_k$ denotes the view-aligned condition for image $I_k$. While prior works typically use such signals only for geometry generation, we apply this unified multi-view condition to guide the joint denoising of both geometry and canonical pointmaps.

\subsubsection{Shared Self-Attention.}
To enable bidirectional information exchange, each DiT block first aggregates a time embedding $e(t)$, geometry tokens $\mathbf{z}_t^{\mathrm{geo}}$, and pointmap tokens from all views $\{\mathbf{z}_{t,v}^{\mathrm{pm}}\}_{v=1}^N$ into a unified sequence. Since the pointmap latents reside in a 2D grid, we flatten them into 1D token sequences to ensure structural compatibility with the geometry modality. We then apply shared self-attention across this joint set:
\begin{equation}
    {\mathbf{z}}_t^{\mathrm{all}} = \mathrm{SelfAttn}\left( [e(t), \mathbf{z}_t^{\mathrm{geo}}, \mathbf{z}_{t,1, \text{flat}}^{\mathrm{pm}}, \dots, \mathbf{z}_{t,N, \text{flat}}^{\mathrm{pm}}] \right).
\end{equation}
Through this shared attention, geometry tokens absorb pixel-aligned correspondence cues from the flattened pointmaps, while pointmap tokens are updated with global geometric context and cross-view consistency information.

\subsubsection{Modality-Specific Condition Injection.} 
After the shared interaction, the latent tokens are separated into two branches to address the heterogeneous requirements of the dual generative modalities:

\paragraph{Geometry Branch.} Since geometry tokens represent a global 3D structure that is not spatially aligned with any single image plane, we employ cross-attention to aggregate multi-view evidence. The geometry branch treats the multi-view image features $\mathbf{c}$ as keys and values, allowing the geometry tokens to adaptively collect object-level context:
\begin{equation}
    {\mathbf{z}}_t^{\mathrm{geo}} = \mathrm{CrossAttn}\left( {\mathbf{z}}_t^{\mathrm{geo}}, \mathbf{c} \right).
\end{equation}

\paragraph{Pointmap Branch.} In contrast, pointmap tokens maintain a strict spatial correspondence with their respective views. To preserve this localized precision, we utilize pixel-aligned feature fusion. For each view $v$, the pointmap tokens are concatenated channel-wise with their corresponding pixel-aligned image features $\mathbf{c}_v$ and fused via a lightweight linear projection $\psi_{\mathrm{pm}}$:
\begin{equation}
    {\mathbf{z}}_{t,v}^{\mathrm{pm}} = \psi_{\mathrm{pm}}\left( [{\mathbf{z}}_{t,v}^{\mathrm{pm}}, \mathbf{c}_v] \right).
\end{equation}

This dual-path conditioning ensures that 3D geometry is informed by view-aggregated global context, while the pointmaps are anchored by precise, localized image guidance. The fused tokens from each branch are then processed through modality-specific feed-forward networks (FFN) before proceeding to the subsequent DiT layer. After $L$ blocks, final projection heads produce the velocities $v_{\theta}^{\mathrm{geo}}$ and $v_{\theta}^{\mathrm{pm}}$.

\subsubsection{Training Objective}
We extend the flow matching paradigm~\cite{rectifiedflow} to a joint state $\mathbf{z}_t$, encompassing the 3D geometry latent $\mathbf{z}_t^{\mathrm{geo}}$ and $N$ per-view pointmap latents $\{\mathbf{z}_{t,v}^{\mathrm{pm}}\}_{v=1}^N$. Our dual-branch transformer $v_{\theta}$ predicts the velocity for both modalities simultaneously, optimized via a joint objective:
\begin{equation}
    \mathcal{L}_{\mathrm{joint}} = \mathbb{E} \left[ \| v_{\theta}^{\mathrm{geo}} - \mathbf{u}^{\mathrm{geo}} \|_2^2 + \lambda_{\mathrm{pm}} \sum_{v=1}^{N} \| v_{\theta,v}^{\mathrm{pm}} - \mathbf{u}_v^{\mathrm{pm}} \|_2^2 \right],
\end{equation}
where $\mathbf{u} = \epsilon - \mathbf{z}_0$ is the target velocity and $v_{\theta}$ is conditioned on $(\mathbf{z}_t, t, \mathbf{c})$. This joint denoising enables geometry and pointmaps to mutually refine their intermediate hypotheses, ensuring the final reconstruction is both globally coherent and pixel-accurate.

}}

{{
\subsection{Robust Camera Pose Recovery}
\label{sec:pose-recovery}

Leveraging the generated dense pixel-to-geometry correspondences, we recover the camera poses relative to the canonical coordinate system through a robust optimization process. For each view $v$, we define a set of correspondences $\mathcal{C}_v$ by mapping foreground pixels ${{\mathbf{p}}}  \in \Omega_v$ to their predicted 3D coordinates in the canonical pointmap $\hat{\mathbf{M}}_v$:
\begin{equation}
\mathcal{C}_v = \left\{ \left( {{\mathbf{p}}}, \hat{\mathbf{M}}_v({{\mathbf{p}}}) \right) \mid  {{\mathbf{p}}}  \in \Omega_v \right\}.
\end{equation}
The camera pose $\hat{\mathbf{T}}_v$ is then estimated by solving the Perspective-$n$-Point (PnP) problem \cite{lepetit2009ep}, minimizing the re-projection error:
\begin{equation}
\hat{\mathbf{T}}_v = \arg\min_{\mathbf{T}_v} \sum_{{{\mathbf{p}}} \in \Omega_v} \rho \left( \left\| \pi(\mathbf{K}_v, \mathbf{T}_v, \hat{\mathbf{M}}_v({{\mathbf{p}}})) - {{\mathbf{p}}}^{\top} \right\|_2^2 \right),
\end{equation}
where $\pi(\cdot)$ is the projection function and $\rho$ is a robust loss. To handle potential outliers near occlusions or boundaries, we employ RANSAC \cite{fischler1981random} for initial estimation, followed by Levenberg-Marquardt refinement on the identified inlier set.

}}

\section{Experiments}
\label{sec:experiments}

\subsection{Experimental Settings}

\label{sec:exp-settings}

{{
\subsubsection{Datasets.}
We train our model on a curated subset of Objaverse-XL~\cite{deitke2023objaversexl} containing $200,000$ objects. For each object, we render $48$ RGB images alongside corresponding canonical pointmaps, providing joint supervision for 3D geometry and dense pixel-to-geometry correspondences. To assess robustness and fidelity, we evaluate on two complementary benchmarks: OmniObject3D~\cite{wu2023omniobject3d}, consisting of real-scanned objects with realistic artifacts, and Dora-bench~\cite{chen2025dora}, which emphasizes fine-grained geometry and topological complexity. We further demonstrate the model's generalization via in-the-wild evaluations.

\subsubsection{Baselines.}
We compare \methodname{} with three groups of baselines: 3D generative methods adapted {{for multi-view inputs}}, 
including the multi-view version of TRELLIS~\cite{xiang2025structured} (TRELLIS-MV) and Hunyuan3D-2.0~\cite{zhao2025hunyuan3d20} (HY3D2.0-MV); a representative generation-reconstruction pipeline, LucidFusion~\cite{he2025lucidfusion}; and recent generative reconstruction methods, including ReconViaGen~\cite{chang2025reconviagen} and CUPID~\cite{huang2025cupid}. 
Since the public implementation of CUPID is restricted to single-view inputs, we implement its multi-view extension (CUPID-MV) by adopting the training-free integration strategy described in the original paper. 
{{All methods are evaluated on the same cases using identical input views and evaluation protocols. TRELLIS-MV uses a training-free multi-view extension without additional multi-view training. For HY3D2.0-MV, we directly use the arbitrary-view inputs from our evaluation setting, without reordering or matching them to fixed front, back, left, or right viewpoints.
For LucidFusion, we convert its reconstructed point cloud to a mesh using Poisson surface reconstruction before evaluation.
}}

\subsubsection{Metrics.}
We evaluate both reconstructed geometry and recovered camera poses. For 3D reconstruction, we report Chamfer Distance (CD) and Voxel IoU at two resolutions (IoU@16, IoU@64). For pose estimation, we report Relative Rotation Error (RRE) and Relative Translation Error (RTE) under both relative and absolute protocols \cite{qin2022geometric}.
{{For absolute geometry and pose evaluation, the generated canonical frame may not share the same azimuth convention as the ground-truth frame. We therefore align the predicted mesh to the ground-truth mesh using only the two meshes, without using either predicted or ground-truth pointmaps. Specifically, we select the best azimuth, scale, and translation from 72 uniformly sampled azimuth candidates, refine the resulting transformation with point-to-point ICP, and apply the final transformation to both the predicted mesh and camera extrinsics before computing the absolute metrics.}}

}}

{{
\subsubsection{Implementation Details}
\label{sec:impl-details}
Our framework employs a dual-branch Diffusion Transformer (DiT). The geometry branch uses a pretrained TripoS{{G}} VAE to encode shapes into $M$ tokens, with LoRA modules integrated into the DiT blocks to adapt the model while preserving its generative priors. The pointmap branch, initialized with random weights, operates on latents from a FLUX-based VAE fine-tuned for canonical pointmap reconstruction. Shared self-attention layers facilitate bidirectional communication between both modalities. We train the model with {{1}}–6 random input views at a resolution of 518 for condition images and a resolution of 296 for pointmap representation. During inference, we jointly generate the geometry and per-view pointmap latents from noise via 25 denoising steps.

}}

\subsection{Experimental Results}
\label{sec:exp-results}

\begin{table*}[!t]
  \centering
  \caption{Quantitative comparison on OmniObject3D and Dora-bench. Geometry is evaluated by CD and Voxel IoU, where IoU is reported as IoU@16 (IoU@64). Camera pose is evaluated by RRE and RTE under relative and absolute protocols. Bold indicates the best performance.}
  \label{tab:quant_results}
  \setlength{\tabcolsep}{3pt}
  \newcolumntype{M}{>{\centering\arraybackslash}p{1cm}}
  \resizebox{\textwidth}{!}{%
  \begin{tabular}{lMMMMMMM@{\hspace{5pt}}|@{\hspace{5pt}}MMMMMMM}
    \toprule
    & \multicolumn{7}{c@{\hspace{5pt}}|@{\hspace{5pt}}}{OmniObject3D} & \multicolumn{7}{c}{Dora-bench} \\
    \cmidrule(lr){2-8} \cmidrule(lr){9-15}
    Method & \multicolumn{3}{c}{Geometry} & \multicolumn{2}{c}{Relative pose} & \multicolumn{2}{c@{\hspace{5pt}}|@{\hspace{5pt}}}{Absolute pose} & \multicolumn{3}{c}{Geometry} & \multicolumn{2}{c}{Relative pose} & \multicolumn{2}{c}{Absolute pose} \\
    \cmidrule(lr){2-4} \cmidrule(lr){5-6} \cmidrule(lr){7-8}
    \cmidrule(lr){9-11} \cmidrule(lr){12-13} \cmidrule(lr){14-15}
    & CD$\downarrow$ & IoU@16$\uparrow$ & IoU@64$\uparrow$ & RRE$\downarrow$ & RTE$\downarrow$ & RRE$\downarrow$ & RTE$\downarrow$ & CD$\downarrow$ & IoU@16$\uparrow$ & IoU@64$\uparrow$ & RRE$\downarrow$ & RTE$\downarrow$ & RRE$\downarrow$ & RTE$\downarrow$ \\
    \midrule
    TRELLIS-MV           & 0.0690 & 0.683 & 0.259 & - & - & - & - & 0.0549 & 0.741 & 0.346 & - & - & - & - \\
    HY3D2.0-MV           & 0.0800 & 0.654 & 0.245 & - & - & - & - & 0.0848 & 0.637 & 0.251 & - & - & - & - \\
    LucidFusion          & 0.2597 & 0.318 & 0.086 & - & - & - & - & 0.2166 & 0.361 & 0.101 & - & - & - & - \\
    ReconViaGen          & 0.0526 & 0.756 & 0.321 & 8.67 & 7.22 & 9.41 & 0.044 & 0.0519 & 0.752 & 0.347 & 13.63 & 15.28 & 13.46 & 0.242 \\
    CUPID-MV             & 0.0876 & 0.656 & 0.279 & 54.43 & 31.44 & 38.29 & 0.065 & 0.1036 & 0.606 & 0.247 & 64.96 & 34.76 & 57.06 & 2.001 \\
    \textbf{\methodname{}} & \textbf{0.0438} & \textbf{0.790} & \textbf{0.394} & \textbf{5.14} & \textbf{4.70} & \textbf{4.95} & \textbf{0.041} & \textbf{0.0371} & \textbf{0.821} & \textbf{0.462} & \textbf{6.18} & \textbf{4.81} & \textbf{4.59} & \textbf{0.056} \\
    \bottomrule
  \end{tabular}
  }
\end{table*}

\subsubsection{Quantitative Results.}
{{
Table~\ref{tab:quant_results} reports quantitative reconstruction results on OmniObject3D and Dora-bench. \methodname{} achieves the best geometry accuracy on both datasets, improving the CD from 0.0526 to 0.0438 on OmniObject3D and from 0.0519 to 0.0371 on Dora-bench compared to ReconViaGen. The IoU gains are equally consistent, particularly at the higher IoU@64 resolution, which underscores the model's superior preservation of fine geometric details. Regarding camera recovery, \methodname{} substantially outperforms ReconViaGen and CUPID-MV across both relative and absolute pose metrics. This performance gap demonstrates that our generated canonical pointmaps provide significantly stronger view grounding and more reliable 2D–3D correspondences than existing methods. Notably, as TRELLIS-MV, HY3D-2.0-MV, and LucidFusion do not directly recover camera poses within our specific evaluation setting, their pose metrics are excluded from the comparison.
}}

\subsubsection{Qualitative Results.}

\begin{figure*}[!htbp]
  \centering
  \includegraphics[width=\textwidth]{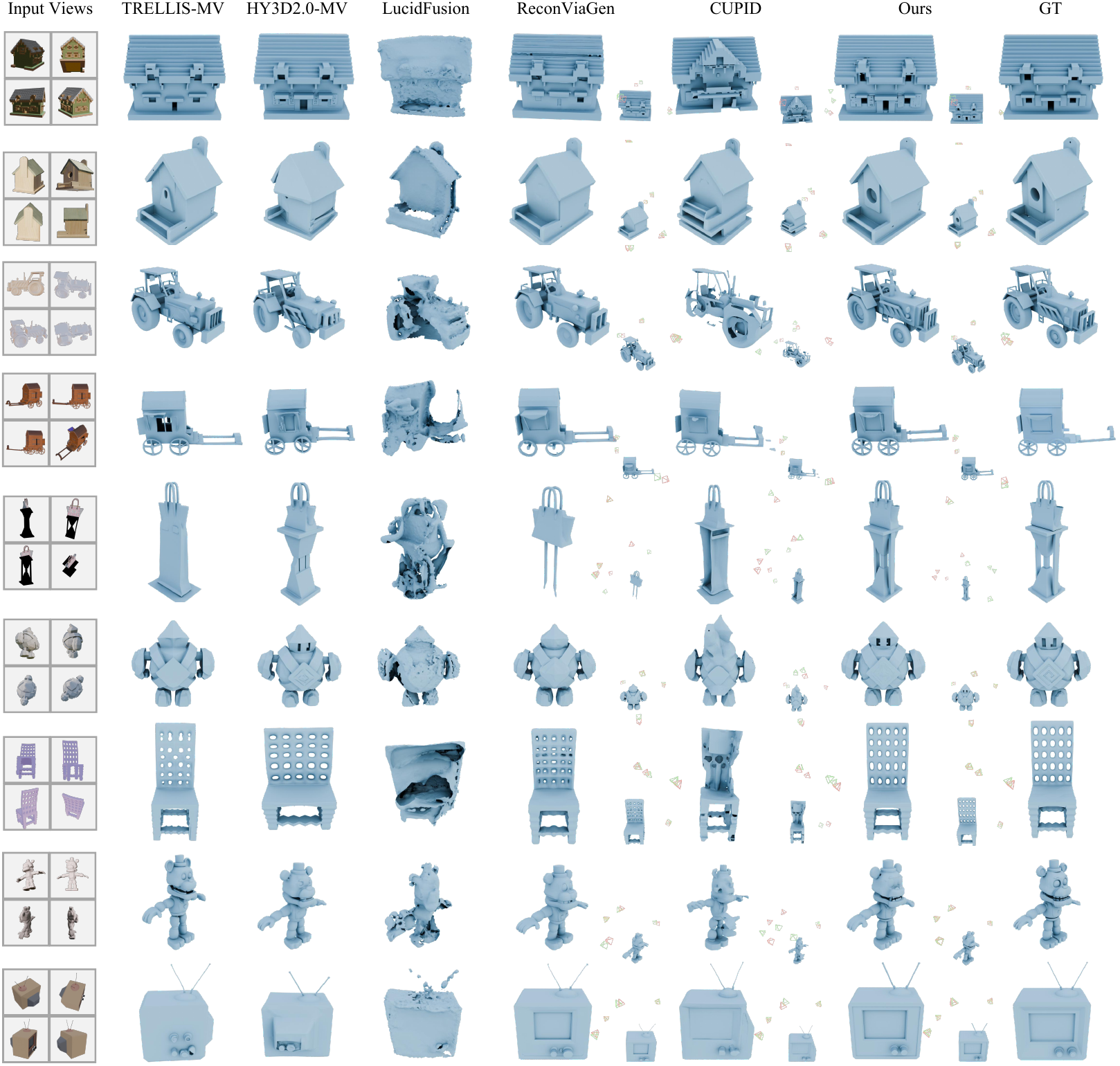}
  \caption{{{Qualitative reconstruction results on benchmark datasets. For each example, we show input views, generated pointmaps, reconstructed shapes, and rendered novel views. Among the compared methods, only CUPID-MV, ReconViaGen, and \methodname{} estimate camera poses; their pose visualizations are shown in the lower-right corner of each case, with ground-truth poses in red and predicted poses in green.}}}
  \Description{Qualitative benchmark comparison showing input views, generated pointmaps, reconstructed shapes, rendered novel views, and camera pose visualizations for methods that estimate poses. In each pose inset, ground-truth camera poses are red and predicted poses are green.}
  \label{fig:qual_benchmark}
\end{figure*}

\begin{figure*}[!htbp]
  \centering
  \includegraphics[width=0.98\textwidth]{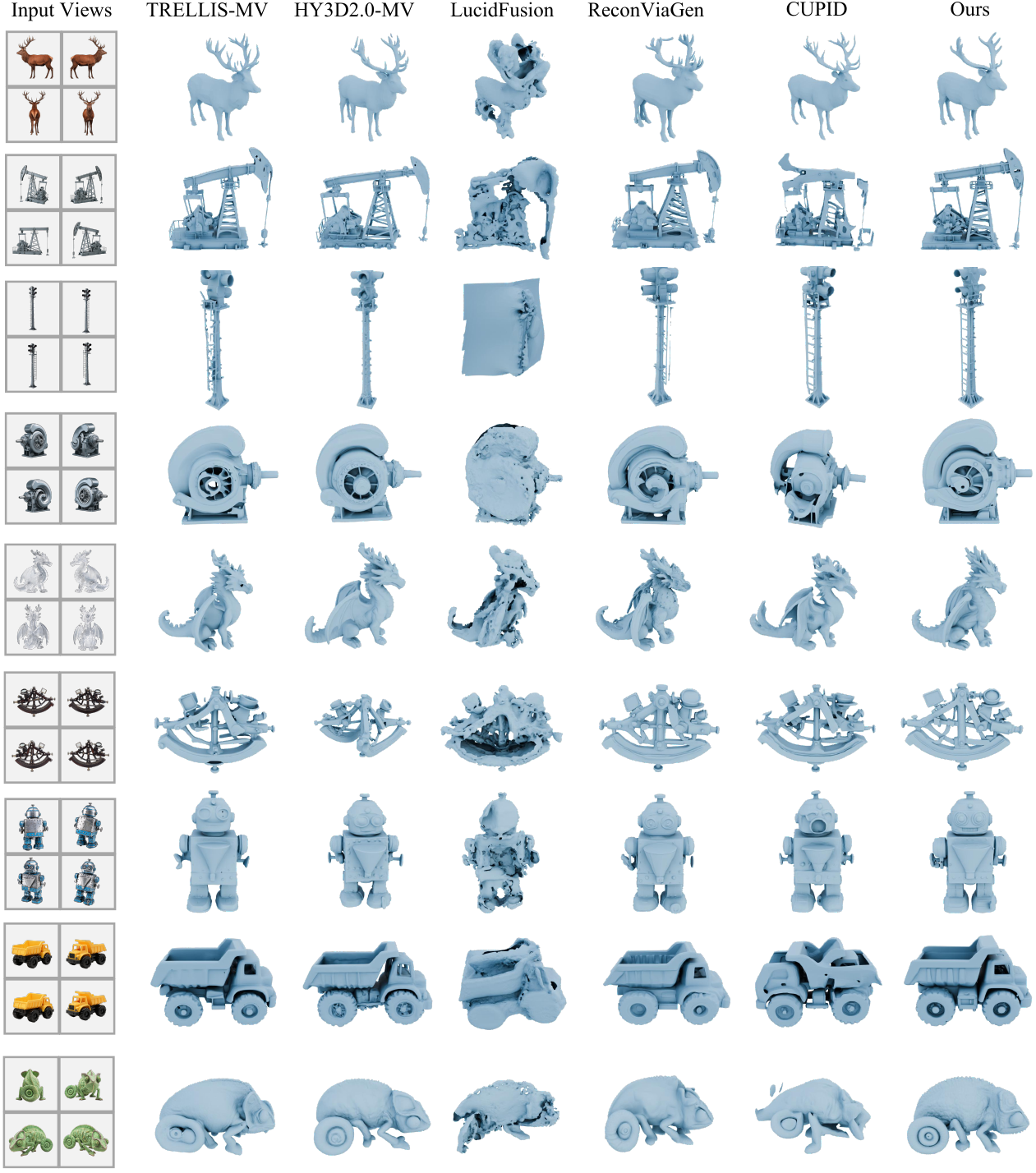}
  \caption{{{Qualitative comparison on challenging multi-view inputs generated by GPT-Image-2. We compare TRELLIS-MV, HY3D2.0-MV, LucidFusion, ReconViaGen, CUPID-MV, and \methodname{}. Mirror-like views and front--back inconsistencies are retained as challenging cases.}}}
  \Description{Qualitative reconstruction examples from challenging multi-view inputs generated by GPT-Image-2, comparing TRELLIS-MV, HY3D2.0-MV, LucidFusion, ReconViaGen, CUPID-MV, and TwinRecon. Each example shows sparse input views and reconstructed shapes.}
  \label{fig:qual_wild} 
\end{figure*}

{{
Figure~\ref{fig:qual_benchmark} provides a qualitative visualization of the reconstruction results across the benchmarks, showcasing the input views, reconstructed meshes, generated canonical pointmaps, and rendered novel views. This comparison highlights two critical capabilities of our framework: the precise alignment of visible geometry with the original observations and the plausible completion of unobserved regions through robust geometric priors. Furthermore, the generated pointmaps facilitate the visualization of dense correspondence fields, offering an intuitive means to inspect the explicit mapping between image pixels and the reconstructed canonical 3D object.
}}

{{

To evaluate generalization beyond curated benchmarks, we evaluate \methodname{} on challenging multi-view inputs. 
For in-the-wild qualitative visualizations only, we further process the VecSet-based geometry generated by \methodname{} with TRELLIS2-MV, which leverages a 512-resolution voxel representation to enhance geometric detail.
As shown in Figure~\ref{fig:qual_wild}, the joint generation of geometry and pointmaps maintains plausible global structure and stable spatial grounding under imperfect observations. All multi-view inputs in this evaluation are generated by GPT-Image-2. We intentionally retain mirror-like views and front--back inconsistencies as challenging inputs.

}}

\subsection{Ablation Study}
\label{sec:ablation}

We ablate the core architectural components of our method on Dora-bench, keeping all other settings fixed. We report geometry quality (CD) and camera pose accuracy (RRE and RTE) under both relative and absolute evaluation protocols (Table~\ref{tab:ablation}).

\begin{table}[!t]
  \centering
  \caption{Ablation of architectural components on Dora-bench. Results are grouped into geometry (CD), relative pose (RRE, RTE), and absolute pose (RRE, RTE).}
  \label{tab:ablation}
  \resizebox{\columnwidth}{!}{%
  \begin{tabular}{lc cc cc}
    \toprule
    & & \multicolumn{2}{c}{Relative pose} & \multicolumn{2}{c}{Absolute pose} \\
    \cmidrule(lr){3-4} \cmidrule(lr){5-6}
    Configuration & CD$\downarrow$ & RRE$\downarrow$ & RTE$\downarrow$ & RRE$\downarrow$ & RTE$\downarrow$ \\
    \midrule
    (a) Full method            & \textbf{0.0371} & \textbf{6.18}  & \textbf{4.81} & \textbf{4.59}  & \textbf{0.056}  \\
    (b) w/o shared self-attn   & 0.0528 & 8.15  & 5.95 & 52.76  & 0.138  \\
    (c) w/o pix-align cond     & 0.0556 & 126.08 & 44.99 & 120.14 & 2.210 \\
    (d) Freeze geom branch     & 0.0539 & 9.08  & 6.70 & 42.35  & 0.113 \\
    \bottomrule
  \end{tabular}
  }
\end{table}

\begin{figure}[t]
  \centering
  \includegraphics[width=\linewidth]{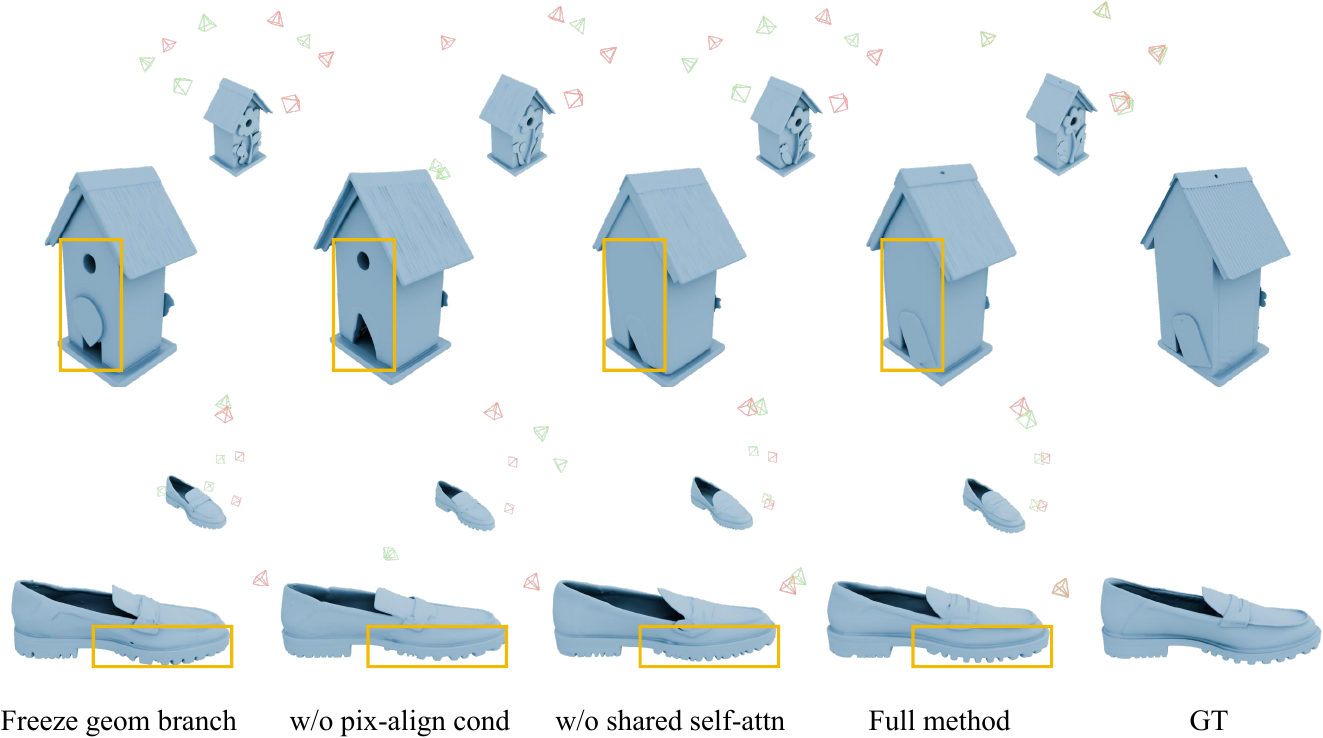}
  \caption{Qualitative ablation results on Dora-bench. We compare the full model with variants that remove shared self-attention, replace pixel-aligned conditioning, or freeze the geometry branch. For each case, the inset in the upper-right corner visualizes the ground-truth camera poses in red and the predicted camera poses in green.}
  \Description{Ablation figure comparing qualitative reconstruction and pose recovery results across the full model and architectural variants. The upper-right inset of each case plots ground-truth camera poses in red and predicted camera poses in green.}
  \label{fig:ablation}
\end{figure}

\paragraph{Shared self-attention enables mutual geometry-pointmap coupling}
Removing shared self-attention (b) causes a large absolute pose degradation (RRE $\times$11.5, from 4.59$^\circ$ to 52.76$^\circ$), while relative pose is less affected. This disparity indicates that cross-modal token exchange is crucial for anchoring cameras to the canonical shape, whereas separate attention only maintains coarse pairwise consistency. Shared self-attention serves as the primary mechanism for coupled joint diffusion, allowing geometry and pointmap latents to synchronize global structural cues with local correspondence information during denoising.

\paragraph{Pixel-aligned fusion ensures correspondence integrity}
Replacing pixel-aligned fusion with standard cross-attention (c) results in catastrophic pose failure (relative RRE 126.08$^\circ$). This suggests that the pointmap branch is fundamentally dependent on spatially-aligned image features. Unconstrained cross-attention lacks the inductive bias necessary to preserve the rigid pixel-to-3D correspondence structure, which is essential for accurate pointmap generation and subsequent pose recovery.

\paragraph{Joint optimization improves geometry and canonical alignment}
Freezing the geometry branch (d) not only degrades geometric fidelity (CD increases by $45.3\%$) but also worsens absolute pose alignment (RRE $\times$9.2). These results confirm that pointmap generation is not merely an auxiliary task; its view-grounded supervision actively regularizes the geometry branch. End-to-end joint optimization is therefore vital for establishing a consistent canonical coordinate system where the generated shape and multi-view correspondences are mutually reinforced.

\section{Applications}

\subsection{{{Visibility-Aware Texture Baking and Inpainting}}}
\label{sec:texture}

{{
The generated canonical pointmap enables a direct mapping between the reconstructed mesh and the observed RGB images. Leveraging these synchronized poses, we implement a visibility-aware color baking pipeline that projects input pixels onto the visible surfaces of the generated geometry. For the remaining unobserved regions, we employ a 3D-native texture inpainting method~\cite{chen2025lafite}; this approach efficiently preserves authentic details from the original images while utilizing generative priors to seamlessly complete unseen areas.
We visualize the resulting textured models in Figure~\ref{fig:app_texture}, with comprehensive implementation details provided in the supplementary.
}}

\begin{figure}[t]
  \centering
  \includegraphics[width=\linewidth]{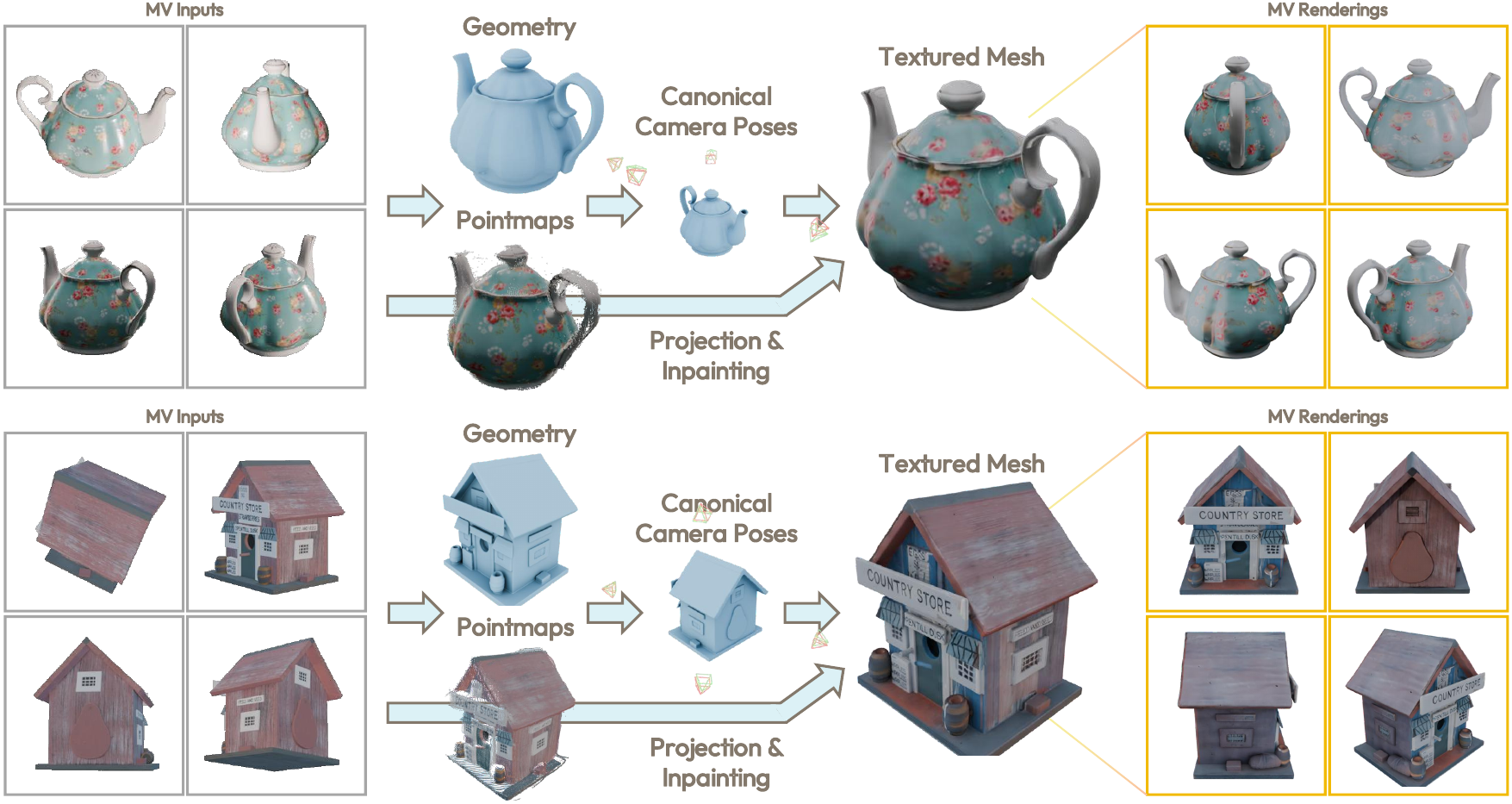}
  \caption{Texture generation from sparse multi-view inputs. The dense pixel-to-geometry correspondence from generated pointmaps allows observed colors to be projected onto the reconstructed mesh, while image inpainting completes texture in unobserved regions.}
  \Description{Texture generation pipeline shown for two objects. Sparse multi-view inputs are used to reconstruct geometry, canonical camera poses, and pointmaps. Observed image colors are projected onto the geometry and image inpainting completes unobserved regions, producing a textured mesh and its rendered novel views.}
  \label{fig:app_texture}
\end{figure}

\subsection{Scene Reconstruction}
\label{sec:scene-recon}
\begin{figure}[t]
  \centering
  \includegraphics[width=\linewidth]{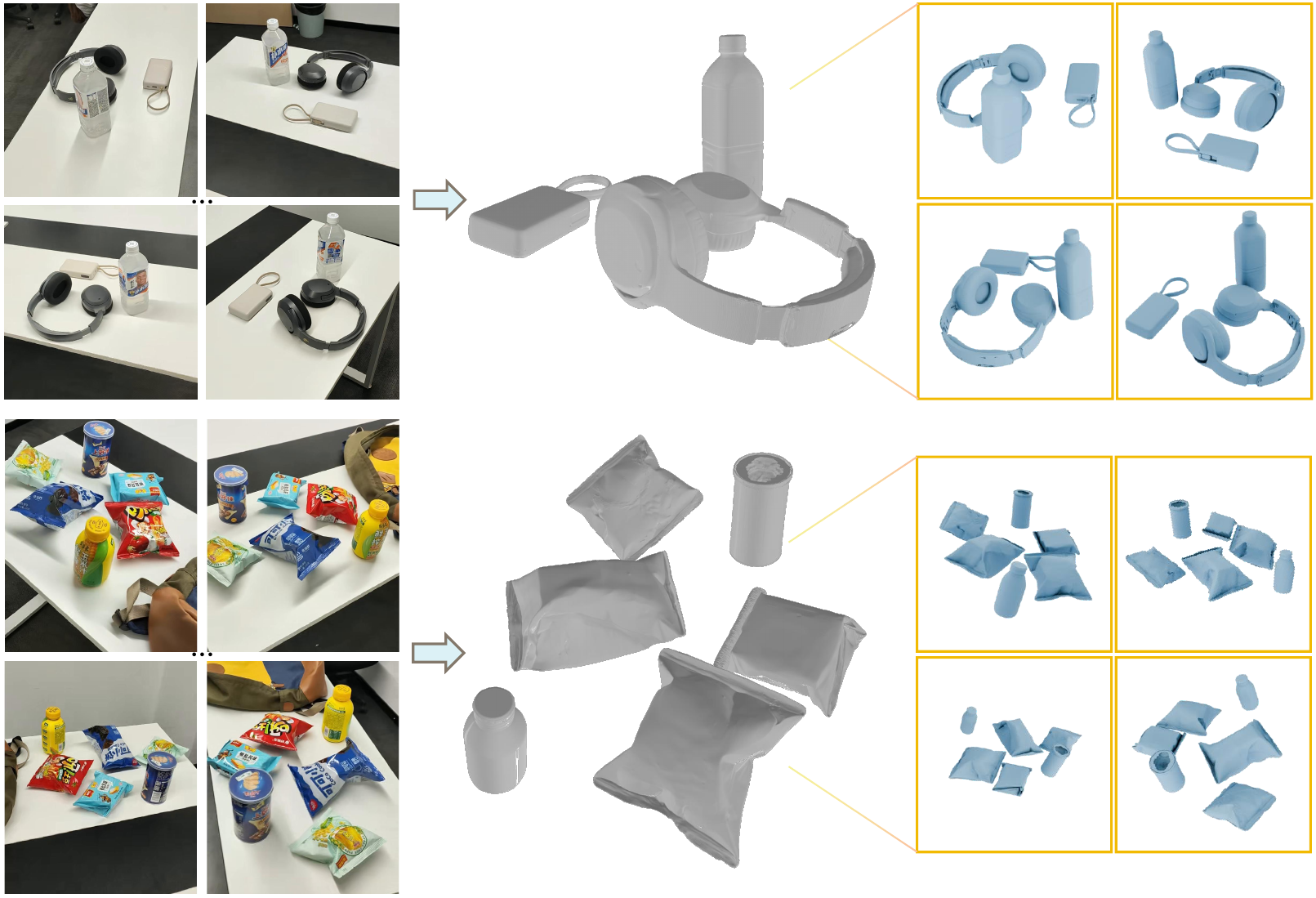}
  \caption{Instance-level scene reconstruction from multi-view images. We segment object instances, reconstruct each object with \methodname{}, and use generated canonical pointmaps to align the reconstructed objects into a shared scene coordinate system.}
  \Description{Scene reconstruction examples showing segmented object instances, per-object reconstructions, and the final reconstructed scene assembled by aligning objects with generated pointmaps.}
  \label{fig:app_scene}
\end{figure}

{{
A natural extension of our framework is instance-level scene reconstruction from multi-view images, as illustrated in Figure~\ref{fig:app_scene}. We first decompose a scene into individual object instances using SAM2~\cite{sam2,sam3}, propagate these masks across views, and process each isolated object through \methodname{} to generate its canonical shape and corresponding pointmaps. The resulting canonical pointmaps then serve as the bridge for dense coordinate alignment between the local object and the global scene.
}}

{{
Specifically, we utilize the dense correspondences provided by two pointmap sources defined on the same image pixels: scene-level pointmaps predicted by VGGT~\cite{wang2025vggt} in the first frame coordinates, and our generated object-level pointmaps in the canonical coordinates. These pixel-wise 3D--3D correspondences allow us to estimate an optimal similarity transformation ($Sim(3)$) that accurately places each reconstructed object into the scene’s world coordinate system. This application demonstrates that our generated pointmaps are not only effective for single-object reconstruction and pose recovery but also serve as a robust primitive for downstream scene-level composition. Further details are provided in the supplementary.
}}

\section{Conclusion}
\label{sec:conclusion}

In this paper, we have presented \methodname{}, a unified generative framework that resolves the fundamental tension between local alignment and global completion in sparse-view 3D reconstruction. By shifting from a decoupled conditioning paradigm to a joint generative formulation, we have demonstrated that 3D geometry and dense pixel-to-geometry correspondences can be effectively modeled within a shared canonical space. Our dual-branch Diffusion Transformer architecture facilitates a symbiotic evolution during the denoising process, where global geometric priors and localized correspondence cues mutually refine each other.

Extensive evaluations on both synthetic and real-world benchmarks show that \methodname{} not only achieves state-of-the-art geometric fidelity but also provides significantly more robust camera pose recovery compared to existing generative or reconstruction-based baselines. Furthermore, the generated canonical pointmaps offer a versatile primitive for downstream tasks, as evidenced by our successful applications in texture generation and instance-level scene reconstruction. We believe that this unified perspective—treating alignment and generation as a coupled, integrated task—paves a promising way for more robust and versatile 3D content creation and scene understanding from limited observations.

\begin{acks}
{{
This work is partially supported by the Shenzhen Loop Area Institute under grant FPF10120260001 and Guangdong Provincial Fund for Distinguished Young Scholars No. 2023B1515020055.
}}
\end{acks}

\bibliographystyle{ACM-Reference-Format}
\bibliography{references}

\end{document}